# Allowable Heating Ratio: A Measurable Criterion for the Reentry Corridor of Reusable Spacecraft

**Hao Sun[1,2,†], Honghao Yue[1,2]**

[1] Research Center of Aerospace Mechanism and Control, Harbin Institute of Technology
[2] Laboratory of Aerospace Embodied Intelligence Technology and Equipment, Harbin Institute of Technology
sunnice@hit.edu.cn
[†]Corresponding author.

## Abstract

A spacecraft returning from orbit must stay within a reentry corridor, and limits on heating and load set its lower boundary. The corridor is usually drawn for new tiles. A tile that has flown has spent part of its life, and its surface may have changed so that the same flow heats it more. This paper defines the allowable heating ratio, the largest factor by which the heat flux on a used tile may exceed that on a new tile before the corridor closes. One formula combines the instantaneous limit with the accumulated history of the tile, and the ratio reached in flight can be measured from the surface temperature after every flight. Heat fluxes recorded on the Space Shuttle indicate that the heating of used tiles near the nose settles at about 1.2 times its early value. Such an increase does not close the corridor if the peak temperature of a new tile stays about 80 °C below the temperature limit. Tile life then decides the number of flights, and one flight of a used tile consumes as much life as about eight flights of a new one. On four return missions of a large reusable spacecraft, one set of tiles would last about 30 to 350 flights. The number follows from two quantities that a single flight of a new tile provides, so measurements on one vehicle can inform the design of another. Holding the heating increase to 5% would multiply the number of flights by about 4.5, whereas a higher temperature limit for a single flight would not raise it. The reentry corridor of a reusable spacecraft can thus be treated as a state that is measured after each flight, updated, and restored where the tile surface can be renewed.

## 1 Introduction

A spacecraft returning from orbit must stay within a corridor of speed and altitude. Below the corridor, aerodynamic heating or deceleration exceeds the limits of the vehicle. Above it, the lift is too small to support its weight [1]. A reusable spacecraft must also keep the temperature of its thermal protection below an allowable value [2]. These boundaries depend on the current state of flight alone. They treat every tile as new, regardless of the number of flights it has made.

Tiles in service change in two ways. Every reentry consumes part of their life, and the consumption rises steeply with temperature. The surface can change as well. The glass coating of a silica tile is a poor catalyst for the recombination of dissociated atoms, a reaction that releases heat at the wall. Contamination by metal oxides makes the coating more catalytic, and the tile then receives a higher heat flux under the same flight conditions. On the second flight of the Space Shuttle, oxidation products from a stainless-steel sensor cover were deposited on the tiles downstream, and the heat flux on these tiles rose by 40% within a single reentry [3]. The first change lowers the heat flux that a tile can withstand, and the second raises the heat flux that it receives. Both move the lower boundary of the corridor upward.

Earlier work has treated parts of this problem. Damage-mitigating control of rocket engines includes accumulated damage in the control law [4], but it does not extend to the reentry corridor. For reusable thermal protection, Gui et al. proposed that the criterion for reuse should shift from requiring undegraded material properties to requiring a predictable and bounded evolution [5]. The bound itself was left open. We are not aware of a study that gives the heating increase a used tile may reach before the corridor closes.

This paper derives that bound and follows its consequences for a vehicle that flies many times. We define the allowable heating ratio as the largest ratio, under equal flight conditions, between the heat flux on a used tile and that on a new tile for which the corridor still exists. It combines the instantaneous limits with the accumulated history of the tile, and it can be compared directly with the ratio measured after a flight. Seen in this way, the corridor is a state of the tiles. It can be measured, it moves from flight to flight, and it can open again if the surface of the tiles is restored. Flight data on reused tiles are scarce, so this paper is a proof of concept, and its numbers indicate orders of magnitude.

Section 2 defines the ratio and relates it to the number of flights. Section 3 describes the return missions, the heating model, and the Shuttle measurements. Section 4 starts from the measured heating of used tiles. It settles at about 1.2 times its early value, and a new tile that peaks about 80 °C below the temperature limit can absorb such a change without losing the corridor. Beyond this margin the life of the tiles decides, and a used tile spends its life about eight times as fast as a new one. The number of flights then depends on two numbers only, which makes it possible to carry measurements from one vehicle to another. Section 4 also compares several changes of material and design. Section 5 discusses the two sides of flight history, the origin of the margin, the restoration of the surface, and the extension to metallic heat shields.

# 2 Allowable Heating Ratio

## 2.1 Definition

All heat fluxes in this paper are cold-wall values, for which the gas enthalpy at the wall is neglected. They depend on the flight condition and the surface properties and are independent of the surface temperature.

A tile is subject to two limits, both found by multiplying the heat-flux history of a flight by a common factor. The instantaneous limit $\dot{q}_{\mathrm{h}}$ is the peak flux at which the surface just reaches the temperature limit of the tile. The history limit $\dot{q}_{\mathrm{l}}(n)$ is the peak flux at which a new tile exhausts its life after $n$ such flights. The upper boundary of the corridor is the highest steady glide, which has the lowest peak flux of all trajectories of a mission. For a new tile this flux is $\dot{q}_{\mathrm{g}}$. Along the highest glide, the smaller of the two limits is the allowable flux $\dot{q}_{\mathrm{a}}$, and its ratio to $\dot{q}_{\mathrm{g}}$ is the allowable heating ratio,

$$\dot{q}_{\mathrm{a}}(n) = \min\{\dot{q}_{\mathrm{h}},\ \dot{q}_{\mathrm{l}}(n)\}, \qquad \Gamma_{\mathrm{a}}(n) = \frac{\dot{q}_{\mathrm{a}}(n)}{\dot{q}_{\mathrm{g}}}. \tag{1}$$

If the heating of a used tile exceeds $\Gamma_{\mathrm{a}}$ times that of a new tile, even the highest glide violates one of the limits, and the corridor closes. The lower boundary of the corridor follows from the same two limits, computed for each deeper trajectory from its own history.

The flight history enters through $n$. A silica tile of the Space Shuttle was allowed 100 uses at 1260 °C and a single use at 1427 °C [6]. With the logarithm of the allowable time taken as linear in temperature, the life law and the equivalent number of flights are

$$t_{\mathrm{a}}(T) = t_0\, 10^{-2(T-T_0)/\Delta T}, \qquad \psi = \sum \int \frac{\mathrm{d}t}{t_{\mathrm{a}}(T)}, \qquad n = \frac{m}{1-\psi}, \tag{2}$$

with $T_0$ = 1260 °C and $\Delta T$ = 167 °C. Here $t_{\mathrm{a}}(T)$ is the time that a tile may spend at temperature $T$, $t_0$ its value at $T_0$, $\psi$ the share of life already consumed, and $m$ the number of flights still planned. A tile that has consumed $\psi$ and must make $m$ more flights of equal consumption is equivalent to a new tile that must make $n$ flights. If the heating still rises from flight to flight, the later flights consume more, and $n$ is a lower bound.

The ratio reached in flight follows from the measured peak surface temperature $T_k$ of flight $k$ and the peak temperature $T_k^{\mathrm{c}}$ calculated for a new tile on the same trajectory,

$$\Gamma_k = \frac{\dot{q}_k}{\dot{q}_k^{\mathrm{c}}} = \frac{\varepsilon(T_k)}{\varepsilon(T_k^{\mathrm{c}})} \left(\frac{T_k}{T_k^{\mathrm{c}}}\right)^4 \frac{1 - c_p T_k^{\mathrm{c}}/h_0}{1 - c_p T_k/h_0} \approx \left(\frac{T_k}{T_k^{\mathrm{c}}}\right)^{\beta}, \tag{3}$$

where temperatures are in kelvin, $\varepsilon$ is the emissivity of a new tile, $c_p$ the mean specific heat of air, and $h_0$ the total enthalpy of the flow. The corridor for the next flight exists if

$$\hat{\Gamma}_{k+1} \leq \Gamma_{\mathrm{a}}(n), \tag{4}$$

where $\hat{\Gamma}_{k+1}$ is the ratio predicted for the next flight from the earlier measurements (Section 3.5). The measured and the allowable ratio are both divided by a computed heat flux. If the same calculation is used for both, an error that they share cancels in the comparison. The origin of the heating increase does not enter, because both limits are set by the surface temperature alone.

## 2.2 Relation to the number of flights

The heating ratio and the number of flights are linked through temperature. A tile surface sheds its heat by radiation, which grows with the fourth power of temperature. A hotter surface receives slightly less heat from the flow, which raises the exponent $\beta$ in Eq. (3) by about 0.1. The emissivity of the coating falls with temperature and lowers it by about the same amount, so $\beta$ remains about 4.0 (Appendix A.1). Near 1640 K, 1% more heating raises the surface temperature by about 4 K, and by Eq. (2) this shortens the life by about 10%. The number of flights $N$ that a tile can make then varies as

$$N \propto \Gamma^{-p}, \qquad p = \frac{2 \ln 10}{\Delta T} \cdot \frac{T_{\mathrm{p}}}{\beta}, \tag{5}$$

where $T_{\mathrm{p}}$ is the surface temperature in kelvin, averaged over the flight with the consumption of life as weight. For the silica tile, $p$ is about 11. Inverting the relation gives the allowable ratio in closed form,

$$\Gamma_{\mathrm{a}}(n) \approx \min\left\{\Gamma_{\mathrm{h}}, \left(\frac{N_1}{n}\right)^{1/11}\right\}, \qquad \Gamma_{\mathrm{h}} = \frac{\dot{q}_{\mathrm{h}}}{\dot{q}_{\mathrm{g}}}. \tag{6}$$

The first term is the bound set by the instantaneous limit, and the second is the flight history. $N_1$ is the number of flights that a new tile could make if its surface never changed. Ten times as many flights lower the allowable ratio by only 19%, while 23% more heating leaves a tenth of the flights. The formula agrees with the integration of individual trajectories to within 2% for 1 to 300 flights (Appendix A.4).

### 2.3 Surface-limited and life-limited reuse

Suppose that the heating ratio of a tile rises during the first flights and then settles at a stable value $\Gamma_{\mathrm{s}}$. If the bound $\Gamma_{\mathrm{h}}$ is smaller than $\Gamma_{\mathrm{s}}$, the surface exceeds the instantaneous limit after a few flights, and unused life cannot prevent this. If $\Gamma_{\mathrm{h}}$ is larger, the surface never reaches the instantaneous limit, and tile life decides the number of flights. A temperature separates the two cases. The surface stays below the temperature limit $T_{\mathrm{h}}$ if a new tile on the highest glide peaks at a temperature $T_{\mathrm{g}}$ that satisfies

$$T_{\mathrm{h}} - T_{\mathrm{g}} \geq T_{\mathrm{h}} \left(1 - \Gamma_{\mathrm{s}}^{-1/\beta}\right), \tag{7}$$

with both temperatures in kelvin. The change of the surface still has a cost in the life-limited case. At the stable level a flight consumes $\Gamma_{\mathrm{s}}^{p}$ times as much life as a flight with a new tile, and the number of flights is

$$N \approx \frac{N_1}{\Gamma_{\mathrm{s}}^{p}} + \sum_{k} \left[1 - \left(\frac{\Gamma_k}{\Gamma_{\mathrm{s}}}\right)^{p}\right]. \tag{8}$$

The sum counts the flights saved while the heating is still rising. The mass, the orbit, and the size of a vehicle enter these relations only through $\Gamma_{\mathrm{h}}$ and $N_1$ (Appendix A.5).

## 3 Data and Method

### 3.1 Return missions

The vehicle is a reusable spacecraft with a diameter of 9 m, and four return missions are considered. The deployment mission releases satellites at several points in orbit, and the computing mission places computing satellites in a dawn-dusk orbit. Both return empty. The station mission brings back 65 t of cargo from a space station, and the retrieval mission brings back 24 t of computing satellites from the dawn-dusk orbit, which is retrograde. One set of tiles is intended to fly 20, 5, 2, and 3 times on these missions, respectively. These goals are assumptions of this study. Air density and wind vary at random, and the guidance tracks a reference drag. The sample contains 732 reentries with depths from the highest glide to beyond the temperature limit. The highest glide of each mission is represented by the median of 186 to 190 reentries.

### 3.2 Heat flux and temperature of a new tile

Heat flux at the nose is computed with the Sutton-Graves formula [7]. Its coefficient is calibrated on a flow-field solution for a vehicle of similar shape [8], in which air is an ideal gas without chemical reactions. According to the correlation of Fay and Riddell [9], such a solution gives about 1.01 times the heat flux on a fully catalytic wall in dissociated air. A new silica tile is far from fully catalytic and must receive less. Arc-jet tests point in the same direction. Silica tiles were cooler than calculated for a fully catalytic wall above 300 $\mathrm{kW/m^2}$ and about as hot as calculated at that value [10]. We take the heat flux on a new tile as the computed value divided by 1.4, the factor by which the flux on the contaminated Shuttle tiles of Section 1 rose in flight. This factor is an estimate.

The surface temperature follows from one-dimensional transient conduction through a 50 mm silica tile on a 4 mm metal wall. The emissivity of the coating was measured on new and flown Shuttle tiles without a clear difference between them [11]. We use the fit $\varepsilon = 0.8436 - 4.47 \times 10^{-5} T$ with $T$ in kelvin [12], which gives 0.77 at 1640 K. The mean specific heat of air is 1100 J/(kg·K), and the total enthalpy is $h_0 = V^2/2 + 2.5 \times 10^5$ J/kg, where $V$ is the speed relative to the air in m/s. The temperature limit for a single flight is 1430 °C, close to the single-use temperature in Section 2.1. The surface temperature is governed almost entirely by the ratio of heat flux to emissivity. The allowable ratio is therefore proportional to the emissivity and inversely proportional to the heat flux on a new tile.

## 3.3 Life of the tiles

The allowable time $t_0$ at 1260 °C is taken as 1,500 min, or 100 flights of 15 min each. This is a convention. In certification tests of Shuttle tiles, each specimen received only five arc-jet cycles of 15 min at this temperature [13]. The value is probably conservative, because other specimens were still intact after 100 cycles of radiant heating at higher temperature [14]. Below 1260 °C, Eq. (2) is an extrapolation, which matters most for the deployment mission.

## 3.4 Heating measured on the Space Shuttle

Scott reported heat fluxes along the lower centerline of the Space Shuttle on flights 2, 3, and 5, reduced to common flight conditions [15]. We removed the tiles that had been sprayed with a catalytic coating, using the records of the coating experiment [16]. The remaining data describe used tiles at five positions and three altitudes. The tile at 28.5% of the body length was replaced before every flight and serves as a control. Reading the figures adds an error of about 2%, and the reduction to common conditions about 3%. All measured ratios refer to flight 2, so they do not show an increase during the first flight.

## 3.5 Corridor update

After flight $k$, the measured ratio corrects the prediction for the next flight,

$$\ln \hat{\Gamma}_{k+1} = \ln \hat{\Gamma}_k + K_k \left( \ln \Gamma_k - \ln \hat{\Gamma}_k \right) + \delta_k, \tag{9}$$

where $\hat{\Gamma}_k$ is the value predicted before flight $k$, $K_k$ the gain of a one-dimensional Kalman filter, and $\delta_k = 0.05$ the expected increase (Appendix A.8). The lower boundary of the corridor moves with the prediction. To illustrate the effect, 3,000 spacecraft are simulated for each mission. The change of the tile surface is drawn from 15 series measured on the Shuttle. The heat-flux calculation carries an error of 15%, the uncertainty adopted for laminar convective heating in an assessment of the Huygens probe [17], and the measured ratio carries an error of 5%, which corresponds to about 20 K. A trajectory counts as safe if, with the true heating, its full temperature history stays below the temperature limit and does not exhaust the life of the tile. The simulation and the calculation of the tables are available at https://gitcode.com/sunhaha1007/allowable-heating-ratio.

# 4 Results

## 4.1 Heating increase of used tiles

Used tiles received more heat, and the change was fast at first (Table 1). The measuring point near the nose lay downstream of no known source of contamination and had never been sprayed, and its three altitudes agree. The heat flux rose by about a tenth after one more flight and by almost a fifth after three. The tile at 28.5% of the body length, which was replaced before every flight, showed no increase on average after one more flight. The vehicle and the flight conditions were the same for all of these tiles, so the increase must come from their history.

The change is more likely catalytic than an aging of the material at high temperature. The emissivity of tiles that had flown five times had dropped by less than 5%, and the experimenters attributed the increase to a higher catalytic efficiency [16]. The increase also does not follow the heat load. The heat flux near the nose is two to three times that at 26% of the body length, yet the increase after three more flights is only about half as large. The position at 26% lies downstream of a metal sensor cover.

**Table 1.** Heating ratio of Space Shuttle tiles relative to flight 2. Values are means over three altitudes with the range in parentheses. The first five rows are used tiles, and the last row is a tile that was replaced before every flight.

| Position along the body | Heat flux on flight 2 ($W/cm^2$) | After one more flight | After three more flights | Upstream of the position |
| --- | --- | --- | --- | --- |
| 2%, near the nose | 15.0 to 16.6 | 1.10 (1.07 to 1.13) | 1.18 (1.17 to 1.20) | no known source |
| 26% | 4.8 to 7.0 | 1.15 (1.11 to 1.19) | 1.35 (1.19 to 1.46) | metal sensor cover |
| 50% | 4.2 to 6.2 | 1.05 (0.98 to 1.11) | 1.16 (1.00 to 1.25) | coated tiles |
| 80% | 3.4 to 4.9 | 1.25 (1.12 to 1.34) | 1.19 (1.16 to 1.25) | coated tiles |
| 90% | 3.5 to 4.3 | 1.16 (1.12 to 1.21) | 0.81 (0.77 to 0.88) | coated tiles |
| 28.5%, always new | 5.6 to 7.4 | 1.00 (0.90 to 1.09) | 1.13 (1.01 to 1.34) | coated tiles on flight 5 |

Near the nose the increase slows down from flight to flight. With flight 2 counted as $k = 1$, the two mean values fix the constants of

$$\Gamma_k = 1 + 0.213\left(1 - 0.517^{k-1}\right), \tag{10}$$

which settles at 1.21. The following sections use this value as the stable heating ratio $\Gamma_s$ of a used tile.

## 4.2 Condition for reuse

With $\Gamma_s = 1.21$ and a temperature limit of 1430 °C, Eq. (7) gives a margin of about 80 °C. A new tile that peaks at about 1350 °C or lower on the highest glide leaves room for the increase seen on the Shuttle. The margin changes by less than 1 °C over the range of speeds in which the peak occurs, 5.9 to 6.9 km/s, and it contains neither the mass nor the orbit of the vehicle. Different vehicles with tiles of this kind can be measured against the same number.

On one side of this condition a vehicle loses its corridor after a few flights, regardless of the life left in its tiles. On the other side it can use the tiles until their life is spent.

## 4.3 Life consumption and number of flights

Meeting this condition does not make a used tile equal to a new one. At the stable level each flight consumes $1.21^{11}$, or about eight times, the life that a flight with a new tile consumes. Integration along the trajectories of the four missions gives 7 to 8 times. One flight of a used tile thus counts for about eight flights of a new one, and a simple count of flights leaves this out. The number of flights $N$ is about one eighth of $N_1$ plus the two flights saved while the heating is still rising.

Table 2 applies this to the four missions. A new tile peaks 150 to 250 °C below the temperature limit, more than the 80 °C required, so tile life decides in all four cases. At the intended number of flights the allowable heating ratio is 1.44 to 1.58, well above the stable ratio of 1.21. One set of tiles lasts about 350, 60, 40, and 30 flights, and every mission meets its goal. With a surface that never changed, the same tiles would last more than seven times as long.

**Table 2.** Allowable heating ratio and number of flights of the four return missions. The bound and the numbers of flights refer to the highest glide, and the numbers of flights are rounded.

| Mission | Return mass (t) | Goal (flights) | Peak of a new tile (°C) | Bound $\Gamma_h$ | $\Gamma_a(n)$ at the goal | Flights $N_1$, unchanged surface | Flights $N$, measured increase |
|---|---|---|---|---|---|---|---|
| Deployment | 203 | 20 | 1180 | 1.87 | 1.58 | 2,500 | 350 |
| Computing | 202 | 5 | 1260 | 1.53 | 1.51 | 480 | 60 |
| Station | 278 | 2 | 1260 | 1.53 | 1.53 | 320 | 40 |
| Retrieval | 231 | 3 | 1280 | 1.44 | 1.44 | 240 | 30 |

Mass and orbit explain the differences between the missions. The deployment mission returns empty at the lowest speed and has the widest margin. The station mission is 75 t heavier. The two returns from the dawn-dusk orbit are about 0.5 km/s faster relative to the air, and they must fly lower because their smaller inertial speed gives less centrifugal relief.

The numbers depend strongly on the heat flux on a new tile. If a new tile already received the full computed flux, the computing, station, and retrieval missions would keep a margin of only about 3% to 9%. This is less than the measured increase, and their corridors would close through the change of the surface before the life of the tiles was spent.

## 4.4 Transfer to other vehicles

Only two numbers in Eq. (6) and Eq. (10) differ between vehicles, the bound $\Gamma_h$ and the number of flights $N_1$ of an unchanged tile. Both follow from the temperature history of a single flight of a new tile. Table 3 gives the number of flights for any pair of them. Up to a bound of about 1.2, the tiles last a few flights at most, even if $N_1$ is large. Beyond it, the number of flights grows with $N_1$ and no longer depends on the bound.

**Table 3.** Number of flights of a tile that heats up as measured near the nose of the Space Shuttle. Bold numbers are limited by the change of the surface, the others by tile life.

| Bound $\Gamma_h$ | New tile below the temperature limit (°C) | $N_1$ = 10 | 20 | 50 | 100 | 200 | 500 |
|---|---|---|---|---|---|---|---|
| 1.05 | 20 | **1** | **1** | **1** | **1** | **1** | **1** |
| 1.10 | 40 | **1** | **1** | **1** | **1** | **1** | **1** |
| 1.15 | 60 | **2** | **2** | **2** | **2** | **2** | **2** |
| 1.20 | 75 | 3 | 4 | **5** | **5** | **5** | **5** |
| 1.25 or more | 90 or more | 3 | 4 | 8 | 14 | 26 | 62 |

The four missions provide a test of the table. Their orbits, speeds, and masses all differ. When their trajectories are scaled to the same bound and the same $N_1$, integration along the trajectories agrees with the table to within 8% in the number of flights, and the limit reached first is the same in every case. A program without flight data of its own can thus start from heating ratios measured on another vehicle with similar tiles and replace them later.

## 4.5 Widening and restoring the corridor

Table 4 compares five changes for the four missions, all of which satisfy the condition for reuse. A temperature limit that is 50 °C higher for a single flight adds no flights, because the surface never reaches the limit. This holds as long as the life law stays the same. A material that also lives longer at a given temperature belongs in the row for tile life. A return mass that is 10% lower gives about 1.7 times as many flights, since the heat flux varies with the square root of the mass (Appendix A.7). Holding the heating increase to 5% gives about 4.5 times as many. A sevenfold life gives almost seven times as many, and a surface that always stays as new gives slightly more than that.

**Table 4.** Number of flights after a single change, relative to the values in the last column of Table 2. The first row assumes that the life law stays the same. If a higher temperature capability also lengthens the life, the row for tile life applies.

| Change | Limit affected | Deployment | Computing | Station | Retrieval |
| --- | --- | --- | --- | --- | --- |
| Temperature limit for a single flight 50 °C higher | temperature | 1.0 | 1.0 | 1.0 | 1.0 |
| Return mass 10% lower | both | 1.7 | 1.7 | 1.7 | 1.7 |
| Heating increase held to 5% | both | 4.4 | 4.6 | 4.5 | 4.5 |
| Tile life seven times as long | life | 7.0 | 6.8 | 6.7 | 6.5 |
| Surface always as new | both | 7.1 | 7.6 | 7.6 | 7.6 |

A smaller heating increase also relaxes the condition for reuse. If the heating settled at 1.05 times that of a new tile, the margin would fall from about 80 to about 20 °C.

Life and surface differ in one respect. Life that has been spent cannot be returned, whereas the surface may be recoverable. The Shuttle data show this for replacement, since the tile that was replaced before every flight did not heat up. A corridor that has closed can be opened again with new tiles. Section 5.4 considers other ways to restore the surface.

## 4.6 Corridor updated from measurements

Table 5 compares three ways to draw the corridor. With the temperature limit alone, 8% to 14% of the trajectories inside the corridor are unsafe. Adding tile life changes nothing, because the account treats the tile as new and does not see the heating increase. With the measured heating ratio the unsafe share falls to 1% to 8%, and at least 94% of the safe trajectories remain. The deployment mission gains most, since its 20 flights provide the most measurements. The update requires neither the cause of the heating increase nor an absolutely accurate heat-flux calculation. The percentages depend on the depths of the trajectories in the sample and serve only to compare the methods.

**Table 5.** Share of unsafe trajectories inside the corridor and, after the slash, share of safe trajectories kept, both in percent. The number of flights is the goal of each mission.

| Basis of the corridor | Deployment<br>20 flights | Computing<br>5 flights | Station<br>2 flights | Retrieval<br>3 flights |
| --- | --- | --- | --- | --- |
| Temperature limit | 11 / 100 | 14 / 100 | 8 / 100 | 14 / 100 |
| Temperature limit and tile life | 11 / 100 | 14 / 100 | 8 / 100 | 14 / 100 |
| Both, updated with the measured ratio | 1 / 94 | 4 / 95 | 6 / 100 | 8 / 97 |

The Shuttle data allow a small check of the same idea. Among 14 series, the heat flux on flight 5 exceeds the value predicted from flight 3 by more than 3% in 2 cases. If the surface state of flight 2 is kept instead, this happens in 4 cases. Both predictions include an increase of 5% per flight.

# 5 Discussion

## 5.1 Two sides of flight history

The early Shuttle flights contain a control experiment that was almost accidental. The tile at 28.5% of the body length belonged to a separate test and was replaced before every flight, while its neighbors stayed in place. By the third flight most of the used tiles had become hotter, and the new one had not. Since the vehicle was the same and the flight conditions had been reduced to a common basis, the tiles differed only in the flights they had made.

Structural fatigue helps to place this observation. In fatigue, history acts on strength. Repeated loads lower the residual strength of a part until it falls below the load [18]. The load takes no notice of the past, and a gust does not grow stronger because the wing has a crack. Life accounting for tiles follows the same picture, with a balance that shrinks from flight to flight. A tile differs from the wing in that its past also changes the load. A surface that has become more catalytic takes more heat from the same flow.

The allowable heating ratio puts both effects on one scale. When the bound lies below the stable level, the second effect closes the corridor by itself, and the remaining life has no use. When the bound lies above it, the second effect is easy to overlook, because life is the limit that is finally reached. The retrieval mission shows its size. One set of tiles with an unchanged surface would make about 240 flights, and with the measured increase it makes about 30. An account that assumes new tiles would still report almost nine tenths of the life as unused at the moment when the tiles are spent.

## 5.2 Origin of the margin

Shuttle tiles became hotter, yet their corridor stayed open, and the reason lies in the design. The heating predictions took no credit for the low catalytic activity of the tiles, and the flights showed less heating than predicted [6]. Figure 7 of that report gives a ratio of 1.6 to 2.0 between fully catalytic and noncatalytic heating on the forward fuselage, so an increase of 20% stayed well inside the margin. This margin had not been planned and came from the limited knowledge of catalysis at the time.

Better predictions make such a margin thinner, because the difference can be exchanged for payload or speed. Engineering has seen similar histories. Sibly and Walker studied the failures of four large metal bridges and concluded that the design rules of the day had usually been followed. A factor of minor importance in earlier structures had become decisive as the scale grew [19]. The change of a tile surface may be a factor of this kind. It did no harm on the Shuttle, and it would close the corridor of a vehicle with a bound below 1.2.

A designer can treat the new tile in two ways. One is to assume that it is almost fully catalytic. The margin on paper is then small, but the corridor is safe as long as the change of the surface is catalytic, since the heat flux can hardly exceed the computed value. For the windward side of the Shuttle nose cap, a complete loss of the low catalytic activity was calculated to give about 1.5 times the heat flux [20]. The other way is to credit the low activity of a new tile, which frees about 40% in heat flux. If all of this is spent on payload or speed, the corridor depends on a surface that never changes. The condition for reuse marks a point between the two. A bound of 1.2 covers the increase seen on the Shuttle, and the step from 1.2 to 1.4 would correspond to about one third more return mass. A better value of the stable level could therefore be exchanged for payload.

### 5.3 State of a single spacecraft

The corridor of a vehicle that has flown no longer describes a vehicle type. It describes one spacecraft with one set of tiles at one moment. Two spacecraft with the same number of flights can have different corridors, and a count of flights does not show the difference.

Two unknowns of different kinds are involved. The error of the heat-flux calculation comes from the model and from the shape of the vehicle, and it remains when the tiles are replaced. The heating increase sits on the surface and starts again with a new tile. The first needs to be measured once and the second after every flight, although the second can be reset. The flights themselves separate the two. The ratio measured on the first flight of a new tile contains only the error of the calculation, and the changes that follow come from the surface.

Other fields have moved from counting to sensing in a similar way. For aircraft structures, Tuegel et al. proposed a model of each individual airframe that is updated with its own flight data [21]. Gas turbines come closer to the tile. Their performance declines quickly at first and more slowly later, the part caused by fouling can be recovered by washing, and the loss shows up as a higher exhaust gas temperature [22]. On a much smaller scale, wire actuators of shape memory alloy lose force during thermal cycling, and their response depends on the loading path. They are hard to model exactly, and many studies use the electrical resistance of the wire itself as the feedback signal [23]. In each case a component changes in a way that is hard to predict, and the change appears in a quantity that is easy to measure. For a tile this quantity is the surface temperature.

### 5.4 Restoration of the tile surface

Development of thermal protection usually aims at higher temperature and longer life. The comparison in Section 4.5 adds a third aim, a surface that changes less in service or can be brought back to its original state. On the four missions, holding the heating increase to 5% multiplies the number of flights by about 4.5, against almost 7 for a sevenfold life, and it also lowers the margin needed for reuse.

Several routes are conceivable. Oxides could be removed between flights. Bare metal parts that oxidize easily could be kept out of the flow upstream of the tiles. The coating itself could be made less sensitive to contamination. In the laboratory, a thin layer of silica on silicon carbide has restored the original catalytic properties after metallic contamination [24]. If something similar works for silica tiles, part of the corridor can be repaired. A restored surface gives back the margin that had been lost, and a corridor that had closed would open again, while the life spent in the meantime stays spent. The data used here support this only for tiles that are replaced. The effect of cleaning or recoating on a flown tile remains to be measured.

### 5.5 Extension to metallic heat shields

The high power in Eq. (5) has two causes that hot structures share. Radiation makes the surface temperature respond weakly to the heat flux, and damage at high temperature accelerates steeply with temperature. For metals limited by creep, the Larson-Miller relation [25] gives an exponent $p$ of 11 to 12 (Appendix A.6), close to the value for silica. If the heating of a metallic panel settled at 1.2 times its initial value, the panel would spend its creep life about ten times as fast as a new one, and Table 3 would give a rough estimate of the number of flights.

This is an outlook. We have no flight data on the heating of reused metallic panels. Oxidation can change both the emissivity and the catalytic activity of a metal, and the combined effect may raise or lower the heating. A series of flights or arc-jet runs with the surface temperature recorded each time would supply the missing curve.

## 5.6 Evidence and further measurements

One record seems to speak against a lasting increase. The NASA report cited in Section 5.2 also states that an analysis of 25 flights found no clear trend of the surface heat flux with the number of flights. This does not exclude a change. If the increase is confined to the first flights, as it appears near the nose, the heat flux varies by only about 2% after the fifth flight, and a long series looks flat. With a scatter of 10% in the data, a statistical test on 25 flights would detect such an increase in fewer than one case in ten. Another possibility is that the source of contamination had gone. Early contamination came mainly from the metal covers of test sensors and from the catalytic coatings sprayed on some tiles, and neither may have remained after the test flights. In the first case a margin for the stable level is justified. In the second the increase can be avoided altogether.

Ground tests have rarely addressed the question. Radiant heating has no dissociated flow, so a change in catalytic activity leaves no trace. Arc jets provide the flow, but contaminants are seldom added, and the surface temperature is seldom compared from run to run. The tests of Chapman are an exception [10]. At a heat flux near the nominal Shuttle condition, a silica tile did not become hotter in six runs. At about four times this flux, the surface temperature rose from 1800 to 1850 K in five runs, which corresponds to 12% more heating, and the author considered a loss of emissivity as a possible cause. The same test with typical metal oxides added would show the increase per flight and the level at which it settles.

Two measurements in flight would add most. One is the peak temperature of a new tile. A factor of 1.4 in heat flux changes it by about 130 °C, far more than the measurement error of about 20 °C, so a single flight could tell the two assumptions of Section 4.3 apart. The other is a used tile and a new tile mounted side by side near the nose and compared during the same reentry, which repeats the accidental experiment of the Shuttle on purpose. The ratio obtained in this way depends neither on a heat-flux calculation nor on the flight conditions. If a tile that has made five flights is still as cool as a new one, a count of flights is sufficient. If the difference reaches 20%, the state of the surface has to enter the corridor.

The limits of this study lie mainly in its data. The increase near the nose comes from one position and three flights, and the stable level is an extrapolation. The reading error alone allows values from 1.17 to 1.34, for which the margin would be 65 to 120 °C and a flight of a used tile would count for 6 to 25 flights of a new one. An increase during the first flight was not recorded and is not included. The heat flux on a new tile is scaled from one published solution, which leaves out transition, gap heating, and the effect of the angle of attack. The life law comes from Shuttle tiles, and their temperature limit for 100 uses has itself been criticized as too high, because the material changes irreversibly at that temperature [26]. Flap hinges and the gaps of control surfaces are heated by other mechanisms and need their own analysis.

# 6 Conclusions

The reentry corridor of a reusable spacecraft depends on the past of its tiles as well as on the present state of flight. The allowable heating ratio expresses both in one formula. It gives the largest heating increase for which the corridor still exists, and after every flight it can be compared with the ratio measured from the surface temperature.

On the Space Shuttle, the heating of used tiles near the nose settled at about 1.2 times its early value. A new tile that peaks about 80 °C below the temperature limit can absorb this change without losing the corridor, and tile life then decides the number of flights. One flight of a used tile consumes the life of about eight flights of a new one. On the four return missions studied, one set of tiles lasts about 30 to 350 flights. The number follows from two quantities of a new tile and can be read from one table, which matches the integration along the trajectories of the four missions to within 8%.

The largest gains lie in the surface and in the life of the tiles. Holding the heating increase to 5% would multiply the number of flights by about 4.5, and a surface that always stays as new more than seven times. A higher temperature limit for a single flight would add nothing as long as the life law stays the same. Life that has been spent is lost, but a surface may be restored, and with it the corridor. The corridor of a reusable spacecraft is in this sense a state that can be measured, updated, and repaired. A used tile and a new tile flown side by side would be the most direct next test of this picture.

# Appendix A. Derivations

This appendix derives the relations of Section 2 and states their conditions and errors. The errors refer to the integration of individual trajectories, in which the heat-flux history of the highest glide is multiplied by a common factor and the surface temperature is computed again by transient conduction.

**A.1 Heating and surface temperature.** The flow transfers heat to the tile in proportion to the difference between the total enthalpy $h_0$ and the enthalpy of the gas at the wall, $c_p T$. Neglecting the latter gives the cold-wall flux $\dot{q}$, so a surface at temperature $T$ receives $\dot{q}(1 - c_p T/h_0)$. Part of this heat is radiated, and the rest, $\dot{q}_\lambda$, is conducted into the tile,

$$\dot{q}\left(1 - \frac{c_p T}{h_0}\right) = \varepsilon(T)\,\sigma T^4 + \dot{q}_\lambda, \tag{A1}$$

where $\sigma$ is the Stefan-Boltzmann constant. The mean specific heat between 0 K and the wall temperature, including the vibration of nitrogen and oxygen, is 1096 to 1105 J/(kg·K) for 1540 to 1703 K, and 1100 J/(kg·K) is used. The total enthalpy contains the static enthalpy of air at 250 K and is 17.7 to 24.1 MJ/kg for speeds of 5.9 to 6.9 km/s. Without conduction, Eq. (A1) becomes

$$\dot{q} = \frac{\varepsilon(T)\,\sigma T^4}{1 - x}, \qquad x = \frac{c_p T}{h_0}. \tag{A2}$$

At a fixed flight condition $h_0$ is constant, so $x$ is proportional to $T$, and its derivative with respect to $\ln T$ is $x$ itself. Taking the logarithm of Eq. (A2) and differentiating with respect to $\ln T$ gives

$$\beta = \frac{\mathrm{d}\ln \dot{q}}{\mathrm{d}\ln T} = 4 + \frac{x}{1 - x} + \frac{\mathrm{d}\ln \varepsilon}{\mathrm{d}\ln T}. \tag{A3}$$

The first term is the radiation law. The second is the hot-wall correction. A hotter surface leaves a smaller enthalpy difference and receives less heat, so a further rise in temperature needs a larger cold-wall flux. The third term is negative because the emissivity falls with temperature. At 6.5 km/s and 1640 K, $h_0$ is 21.4 MJ/kg and $x$ is 0.084. The second term is then 0.092 and the third −0.095, which gives $\beta$ = 4.00. For speeds of 5.9 to 6.9 km/s and temperatures of 1450 to 1700 K, $\beta$ lies between 3.99 and 4.02, and 4.0 is used throughout.

The total enthalpy at the peak is the same for the measured and the calculated temperature of one trajectory. Applying Eq. (A2) to both and dividing gives Eq. (3). The power of 4.0 differs from the exact expression by 0.1% for $\Gamma$ = 1.26 and by 0.2% for $\Gamma$ = 1.5. The result is an equivalent ratio, the factor by which the heat flux on a new tile would have to rise to produce the measured temperature. A used tile that receives the flux $\dot{q}_{\mathrm{u}}$ and has the emissivity $\varepsilon_{\mathrm{u}}$ satisfies $\dot{q}_{\mathrm{u}}(1 - x) = \varepsilon_{\mathrm{u}}\sigma T^4$, and comparison with Eq. (A2) gives

$$\Gamma = \frac{\dot{q}_{\mathrm{u}}}{\dot{q}^{\mathrm{c}}} \cdot \frac{\varepsilon}{\varepsilon_{\mathrm{u}}}. \tag{A4}$$

Both limits depend on the surface temperature only, so an increase in heat flux and a loss of emissivity with the same $\Gamma$ have the same effect on the corridor.

These relations assume that the surface follows the heat flux without delay and that conduction is small. The response time of the surface at 1640 K is about 0.05 s, far shorter than the changes of the heat flux. The conducted flux at the peak is about 1% of the radiated flux and lowers $\beta$ by about 0.02. The fluxes reported for the Shuttle are radiated fluxes derived from the surface temperature. Converting them to cold-wall fluxes changes the ratios in Table 1 by less than 1%, and no correction is applied.

**A.2 Life law and equivalent number of flights.** The life law in Eq. (2) passes through 100 uses at 1260 °C and one use at 1427 °C. With equal time per use, the allowable times at the two temperatures have the same ratio of 100. Between them the law interpolates, and outside it extrapolates. When the temperature varies, the time $\mathrm{d}t$ spent at $T$ consumes the share $\mathrm{d}t/t_{\mathrm{a}}(T)$ of the life, and the shares are added in any order. This linear rule goes back to tests on the rupture strength of steels at high temperature [27], and we know of no dedicated tests on tile coatings.

Let a tile have consumed the share $\psi$, and let $m$ flights remain with the consumption $u$ each. Its life is just exhausted if

$$mu = 1 - \psi, \qquad u = \frac{1 - \psi}{m} = \frac{1}{n}. \tag{A5}$$

A new tile that is exhausted after $n$ flights also consumes $1/n$ per flight. Both tiles allow the same consumption per flight and hence the same heat flux, which gives $n = m/(1 - \psi)$. If the remaining flights have different heating ratios $\Gamma_j$, the condition for the next flight $k+1$ contains the sum of their consumption,

$$n = \frac{1}{1-\psi} \sum_{j=k+1}^{k+m} \left(\frac{\Gamma_j}{\Gamma_{k+1}}\right)^p . \tag{A6}$$

With rising heating the sum exceeds $m$, and $m/(1-\psi)$ is a lower bound.

**A.3 Exponent of the number of flights.** Let a flight be represented at first by a constant temperature $T_1$ over a fixed time, and let a new tile make $N_1$ such flights. If the heating changes by the factor $\Gamma$ and $\beta$ is constant, Eq. (A3) gives $T = T_1 \Gamma^{1/\beta}$. Inserting this in Eq. (2) gives

$$\frac{N}{N_1} = \exp\left[-p\beta\left(\Gamma^{1/\beta} - 1\right)\right], \qquad p = \frac{2 \ln 10}{\Delta T} \cdot \frac{T_1}{\beta}, \tag{A7}$$

and an expansion in $\ln \Gamma$ gives

$$\ln \frac{N}{N_1} = -p \ln \Gamma \left(1 + \frac{\ln \Gamma}{2\beta} + \cdots\right). \tag{A8}$$

The leading term is Eq. (5). The second term amounts to 2.9% of the first for $\Gamma = 1.26$ and to 5.1% for $\Gamma = 1.5$.

In a real flight the temperature varies, and the consumption of one flight is $u = \int \mathrm{d}t/t_\mathrm{a}(T)$. By Eq. (2), the logarithm of $1/t_\mathrm{a}$ changes with temperature at the rate $2 \ln 10/\Delta T$. By Eq. (A3), the temperature changes with $\ln \Gamma$ at the rate $T/\beta$. Multiplying the two rates, integrating over the flight, and dividing by $u$ gives the exponent near $\Gamma = 1$,

$$p = \frac{\mathrm{d} \ln u}{\mathrm{d} \ln \Gamma} = \frac{2 \ln 10}{\Delta T} \left\langle \frac{T}{\beta} \right\rangle \approx \frac{2 \ln 10}{\Delta T} \cdot \frac{T_\mathrm{p}}{\beta}, \qquad T_\mathrm{p} = \langle T \rangle. \tag{A9}$$

The brackets denote an average weighted with $1/t_\mathrm{a}(T)$, that is, with the consumption of life. Most of the life is consumed in the hottest phase, and $T_\mathrm{p}$ lies about 20 K below the peak temperature. For a new tile on the four missions $p$ is 10.0 to 10.6. It rises slightly as the tile becomes hotter, and 11 is used for all missions.

**A.4 Closed form.** If the heating rises by the factor $\Gamma$, the peak flux on the highest glide becomes $\Gamma \dot{q}_\mathrm{g}$ and reaches $\dot{q}_\mathrm{h}$ at $\Gamma = \Gamma_\mathrm{h}$. This is the first term of Eq. (6). Solving Eq. (A7) for $\Gamma$ gives the ratio at which $n$ flights just exhaust the life,

$$\Gamma_\mathrm{l}(n) = \left[1 + \frac{\ln (N_1/n)}{p\beta}\right]^\beta \approx \left(\frac{N_1}{n}\right)^{1/p} . \tag{A10}$$

With $y = \ln (N_1/n)/p$, the exact form equals $\exp\left[y - y^2/(2\beta) + \cdots\right]$, so the approximation requires $y^2 \ll 2\beta$. Taking $p = 11$ and the smaller of the two terms gives Eq. (6), with an error below 2% for 1 to 300 flights on the four missions.

**A.5 Stable heating.** Let the heating ratio settle at $\Gamma_\mathrm{s}$. If the bound equals $\Gamma_\mathrm{s}$, the surface of a used tile just reaches $T_\mathrm{h}$, and Eq. (3) gives the peak temperature of the new tile as $T_\mathrm{g} = T_\mathrm{h} \Gamma_\mathrm{s}^{-1/\beta}$ in kelvin. The difference is the right side of Eq. (7). For a limit of 1430 °C and $\Gamma_\mathrm{s} = 1.21$ it is about 80 °C, or 5% of $T_\mathrm{h}$. The speed enters only through $\beta$. If the bound is larger than $\Gamma_\mathrm{s}$, flight $k$ consumes $\Gamma_k^p/N_1$ and the life is spent when these shares add up to one. Splitting $\Gamma_k^p$ into its stable value and the remainder gives Eq. (8). For the increase in Eq. (10) the sum in Eq. (8) is about 2 after rounding to whole flights.

**A.6 Metals limited by creep.** The Larson-Miller relation assumes that $T(C + \log_{10} t_\mathrm{r})$ is constant at a given stress, where $T$ is in kelvin and $t_\mathrm{r}$ is the rupture time in hours. Differentiation gives

$$\frac{\mathrm{d} \ln t_\mathrm{r}}{\mathrm{d} \ln T} = -\ln 10 \, (C + \log_{10} t_\mathrm{r}). \tag{A11}$$

If the stress does not change with the heating and life is consumed linearly, the number of flights is proportional to $t_\mathrm{r}$. With Eq. (A3),

$$p = \frac{\ln 10}{\beta} (C + \log_{10} t_\mathrm{r}). \tag{A12}$$

For a constant emissivity $\beta$ is 4.1. With the usual constant $C = 20$ and rupture times of 1 and 100 h, $p$ is 11.2 and 12.4. The relation holds for metallic structures that are cooled by radiation alone. It has not been compared with measurements here.

**A.7 Return mass.** The highest glide is close to an equilibrium glide, in which the vertical part of the lift balances the weight minus the centrifugal force,

$$\frac{1}{2} \rho V^2 S C_\mathrm{L} \cos \varphi = M \left( g - \frac{V_\mathrm{i}^2}{R} \right), \tag{A13}$$

where $\rho$ is the air density, $S$ the reference area, $C_\mathrm{L}$ the lift coefficient, and $\varphi$ the bank angle. $V$ and $V_\mathrm{i}$ are the speeds relative to the air and in inertial space, $M$ is the return mass, $g$ the gravitational acceleration, and $R$ the distance from the center of the Earth. If the angle of attack and the bank angle depend on speed in the same way for every mass, $\rho$ is proportional to $M$ at a given speed. The cold-wall flux varies as $\rho^{1/2} V^3$ and therefore as $M^{1/2}$, and the speed at the peak does not change. Drag is proportional to $\rho$ as well, so the deceleration and the time spent in each range of speed are independent of $M$. A change of mass multiplies the whole heat-flux history by a common factor, and

$$\Gamma_\mathrm{a} \propto M^{-1/2} \tag{A14}$$

for both limits. Simulations of the retrieval mission with 4 and with 1 instead of 8 satellites under identical random conditions gave exponents of −0.50 and −0.48, each from 76 pairs.

**A.8 Corridor update.** Equation (9) is a one-dimensional Kalman filter for $\ln \Gamma_k$, which contains the change of the surface and the error of the heat-flux calculation. Let $P_k$ be the variance of the prediction before flight $k$, $r = 0.05$ the standard deviation of the measurement, and $s = 0.08$ that of the departure from the expected increase. Then

$$K_k = \frac{P_k}{P_k + r^2}, \qquad P_{k+1} = (1 - K_k) P_k + s^2. \tag{A15}$$

The filter starts from $\ln \hat{\Gamma}_1 = 0$ and $P_1 = 0.15^2$, which describes a new tile with a heat flux known to 15%. The gain is 0.90, 0.78, and 0.77 for the first three flights and stays at 0.77 afterwards. A trajectory lies inside the corridor for flight $k$ if the peak temperature computed with $\hat{\Gamma}_k$ does not exceed the temperature limit and the consumption computed with $\hat{\Gamma}_k$ does not exceed the life left after the measured flights.

In the simulation of Section 4.6, the error of the heat-flux calculation is one fixed value for each spacecraft. The change of the surface is taken with equal probability from the 15 series measured on the Shuttle. Flights 1, 2, and 4 of the simulation correspond to flights 2, 3, and 5 of the Shuttle, a missing flight is interpolated geometrically, and the ratio stays constant afterwards. The trajectory flown is drawn from the 30% with the lowest heating of a new tile.